\documentclass[pmlr,twocolumn,10pt]{jmlr}
\usepackage[T1]{fontenc}
\usepackage{lmodern}
\usepackage{booktabs}
\usepackage{array}
\usepackage{float}
\usepackage{needspace,flushend}
\makeatletter
\def\ps@preprint{%
  \def\@oddhead{\footnotesize\itshape Preprint\hfill}%
  \def\@evenhead{\@oddhead}%
  \def\@oddfoot{\hfill\thepage\hfill}%
  \def\@evenfoot{\@oddfoot}%
}
\makeatother

\newcommand{\llms}{categories}
\newcommand{\llmh}{category history}

\title[TRIAL PREDICTION WITH REVISION HISTORIES]{Can Registry Revision Histories Improve Point-in-Time Forecasts of Clinical Trial Progression?}
\author[Cho, Zhao, and Lo]{%
  \makebox[\linewidth][c]{\textbf{Joonhyuk Cho, Chaoyi Zhao, and Andrew W. Lo}}\\
  \makebox[\linewidth][c]{\textnormal{Massachusetts Institute of Technology}}}
\hypersetup{pdfauthor={Joonhyuk Cho, Chaoyi Zhao, and Andrew W. Lo}}

\hypersetup{hidelinks,pdftitle={Can Registry Revision Histories Improve Point-in-Time Forecasts of Clinical Trial Progression?}}

\begin{document}
\maketitle
\raggedbottom
\thispagestyle{preprint}

\begin{abstract}
Static snapshots of clinical trial registries omit how a record evolved to its current state. To test whether that revision history improves outcome forecasting, we rebuilt 2.80 million point-in-time ClinicalTrials.gov trial-quarters from the registry versions posted by each quarter end, and predicted upcoming public reports of trial completion or early stopping (termination or withdrawal) within 6, 12, 24, or 36 months on held-out trials. In the 12-month evaluation (1,460,557 held-out trial-quarters, 2018--2024), adding structured revision history to a baseline of current registry fields and protocol text reduced three-class Brier loss by 1.06\% (paired 95\% CI 0.98\% to 1.15\%). Among the 5\% of trial-quarters flagged at each quarter end, the proportion followed by an early-stopping report within 12 months rose from 12.8\% to 14.0\% (95\% CI for the difference, 0.9 to 1.4 percentage points). On the test years shared by all horizons (2018--2022), structured history reduced loss by 1.10\% at 6 months and 1.02\% at 12 months, and by less at 24 and 36 months (0.70\% and 0.50\%). Gains were largest after recent changes: among trial-quarters whose enrollment was revised in the past three months, history reduced Brier loss by 2.56\% (2.25\% to 2.86\%), versus 0.44\% in records not updated for more than a year. In those enrollment-revised trial-quarters, history also raised early-stopping average precision from 0.093 to 0.162.
\end{abstract}

\section{Introduction}
\begin{figure*}[t]
\centering\includegraphics[width=\textwidth]{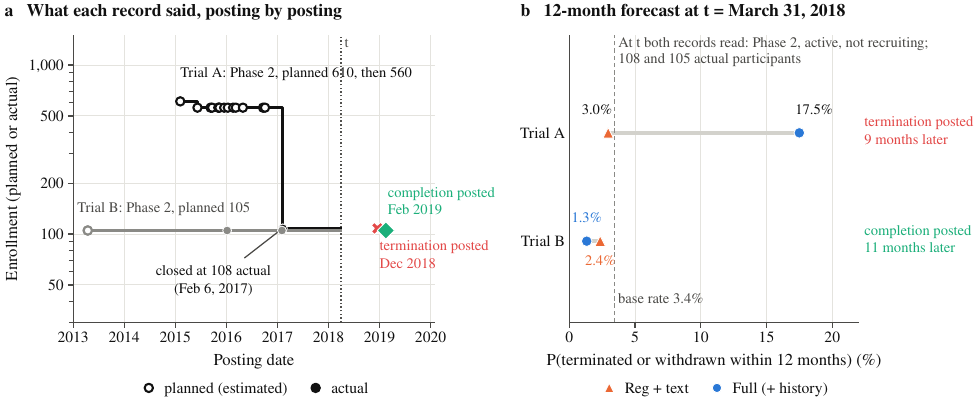}
\caption{Similar current enrollment, different enrollment histories (two held-out trials, 12-month forecasts). (a) Planned (open circles) or actual (filled) enrollment shown by each public version up to the quarter end $t$ (dotted line, March 31, 2018), and the terminal report that followed (cross: termination posted; diamond: completion posted). Trial A (NCT02357147) planned 610 participants, lowered the target to 560, and in February 2017 reported 108 actual participants with recruitment closed; at $t$ its record no longer stated the original target. Trial B (NCT01831531) planned 105 and enrolled 105. (b) Probability of a termination or withdrawal report within 12 months at $t$, from current registry fields and protocol text (Reg + text) and from the full model, which adds the record's history; the dashed line is the 12-month base rate.}
\label{fig:example}
\end{figure*}
Two trials can show similar snapshots for very different reasons. On March 31, 2018, two Phase 2 cancer trials were both listed as active but no longer recruiting, with 108 and 105 participants enrolled (Figure~\ref{fig:example}). One had planned 105 participants; the other had planned 610, lowered its target to 560, and reported in February 2017 that recruitment had closed at 108. Does knowing that history improve forecasts of completion or early-stopping reports? A model trained on a static snapshot of current registry fields and protocol text cannot see that trajectory. For the trial that reported 108 participants after planning for 610, adding history raised the predicted probability of a termination or withdrawal report within a year from 3.0\% to 17.5\%, and it posted a termination report nine months later. For the trial that enrolled its planned 105 participants, the predicted probability fell from 2.4\% to 1.3\%, and it went on to complete. That blind spot matters as automated models take on larger roles in decision-making.

Data backfilling creates a second problem. Datasets that overwrite older records with values updated later are common, and using such retrospectively updated fields can make historical evaluation overly optimistic relative to forecasting with information available at the time \citep{kapoor}. For example, NCT02940509 was listed as active in every public version through July 2021, and almost every update pushed its expected completion date back by about a year. Its May 2022 record then reported that the trial had been terminated, with an actual completion date of February 2018. A dataset built from that final record would treat the trial as finished from 2018, although ClinicalTrials.gov first listed the trial as terminated in May 2022. To avoid both backfilling and missing version histories, we reconstruct each clinical trial record as it stood at every quarter end from revision-specific registry records, using their recorded or estimated posting dates \citep{ctgovhistory, archive}. This design captures the sequence of public revisions and limits each forecast's registry inputs to versions dated on or before the forecast date.

Previous work shows how much information trial designs can carry. HINT combined molecular structure, disease, and eligibility criteria to predict whether a drug trial would meet its primary endpoints \citep{hint}. SPOT learned from sequences of related trials \citep{spot}, while AutoCT used language-model agents to develop interpretable predictors from public information \citep{autoct}. CT Open brings the critical issue of look-ahead bias to the forefront by checking whether trial results were already public before a forecasting challenge began \citep{ctopen}.

Related work has specifically examined early termination and protocol revisions. \citet{elkin} combined structured registry features and learned embeddings to predict early termination, while \citet{kavalci} examined associations between trial design and termination. Both studies derived predictors from a single registry extract. For fields revised after registration, the extracted values could therefore differ from those available when the trial was designed. A complementary line of research has investigated how clinical trial protocols evolve. \citet{amend} tracked changes in eligibility criteria across protocol versions, and \citet{ferdowsi} incorporated major protocol revisions into retrospective definitions of trial risk. More directly, \citet{kullman} found that enrollment reductions and primary-outcome changes observed at fixed landmarks were associated with subsequent termination in industry-sponsored phase 2--3 drug trials, while \citet{purevdorj} used an LLM-assisted pipeline to characterize registry changes and their retrospective associations with primary endpoint positivity.

Together, these studies show that registry revisions carry meaningful signal about clinical trial progression. Less well understood, however, is how much predictive value the accumulated revision history adds beyond a trial's current state. A revision may introduce new information, yet its consequences may already be reflected in the latest registry record, making parts of the history redundant. Conversely, trials with similar current records may have followed very different trajectories that point to different prospects for completion or early stopping.

We use dynamic landmarking for competing outcomes \citep{landmark}. Each quarter end serves as a landmark at which we update the forecast for every active trial using the registry history dated on or before that day. For each horizon (6, 12, 24, or 36 months), we include only quarter ends with complete follow-up, excluding right-censored cases, so the archived record, if complete and correct, shows whether the trial reached a terminal report or had no public terminal report within the window. We can therefore fit a separate multiclass model at each horizon to estimate the probabilities of a first public report of completion or early stopping (termination or withdrawal), alongside the probability that the trial remains unresolved.

On held-out trials, we build a baseline from the record available at each quarter end, using current registry fields and protocol-text embeddings, and measure what adding structured revision history (such as edit patterns, days since the most recent change, and enrollment reductions) contributes. In doing so, we test how much version history improves the model's view of a trial's situation, giving it the same historical context an experienced human analyst would examine. We also evaluate how well the forecasts rank early stops and find stopped trials under a fixed review budget, and ask when history helps, which parts of it matter, how much of it is needed, whether the gain holds under a competing-risks formulation, and how much of it reflects delayed public reporting.

\section{Cohort and Outcome}
\label{sec:cohort}
Section 801 of the Food and Drug Administration Amendments Act of 2007 expanded registration on ClinicalTrials.gov and required applicable trials to report recruitment-status changes within 30 days \citep{fdaaa801}; its implementing rule took effect in January 2017 \citep{hhsfinalrule}. Our first forecast date is therefore March 31, 2008, and the version in force at each forecast date must have been posted on or after January 1, 2008; earlier versions remain available as history.

We included interventional trials in the Anamnesis Data archive through June 30, 2026, regardless of statutory coverage \citep{archive}, and kept the last version of each posting day. We dropped 31 registrations that the archive marks as obsolete (merged into another trial's registration) and, for 219 trials, every version from the first one posted before its submission date. No version was out of sequence, undated, or posted earlier than its predecessor. Forecasts are made at quarter ends (March 31, June 30, September 30, and December 31) and read only versions posted on or before that date.

At each quarter end, a trial was in the cohort if its record showed an active status (not yet recruiting, recruiting, enrolling by invitation, or active, not recruiting) and it had posted at least one update since registration. A suspended trial was not forecast until it resumed, because a suspension is a pause, not an outcome; the suspension stayed in its history. We also excluded stale records with a rule modeled on ClinicalTrials.gov's ``Unknown status'' \citep{ctgovstatus}: an active status, not verified for more than two years, and an expected completion date that has passed or is missing (the registry also shows such records as Unknown when they are enrolling by invitation or lack the date). This excluded 620,270 trial-date pairs (18.1\%), leaving 2,800,204 pairs from 255,479 trials, which we call trial-quarters.

\Needspace{5\baselineskip}
\paragraph{Event Date and Labels.}
A trial's event date $T$ is the day the registry first posted a status of completed, terminated, or withdrawn (\texttt{last\_update\_post\_date}); $T=\infty$ if it never did. A trial that ended on March 1 and whose update was posted on April 10 has $T$ on April 10. For a forecast at quarter end $t$ with horizon $h$ months, the label is that status if $t<T\leq t+h$ and unresolved otherwise. We used only quarter ends whose window closed by the cutoff, so every label is fully observed.

A trial leaves the cohort permanently at $T$, just as a subject leaves the risk set at its first event in a competing-risks analysis; no quarter end on or after $T$ is included. $T$ is read from every version, including earlier versions posted the same day, and if a trial posted more than one terminal status that day, the first decides the label. Of the 183,832 cohort trials with a terminal report by the cutoff, 2,635 (1.4\%) later reverted to an active status, and 83\% of those eventually posted a terminal status again; these reactivated trials do not re-enter the cohort.

According to ClinicalTrials.gov definitions, a withdrawn trial stopped before enrolling its first participant, whereas a terminated trial stopped early after enrollment began, with no plan to resume \citep{ctgovstatus}. Because both statuses represent premature discontinuation and are rare events (Table~\ref{tab:outcome-distribution}), we merge them into a single early-stopping outcome and forecast three classes: unresolved, completed, and terminated or withdrawn.

Sponsors may complete, abandon, or stop a trial without updating the registry, leaving it in an active status indefinitely \citep{jones}. The Unknown-status rule removes the most clearly dormant records, but others remain. Our endpoint is public registry disclosure, so such trials are unresolved, not censored: unresolved means no public terminal report within the window, not that the trial is still running, and completion and early stopping mean their first public reports. The trial progression of our title refers to these reports.

Table~\ref{tab:outcome-distribution} shows the held-out outcomes. At 12 months, 17.58\% of trial-quarters were followed by a completion report and 3.42\% by termination or withdrawal. Because early stops are rare yet practically important, and overall Brier loss is dominated by the more common outcomes, Section~\ref{sec:secondary-metrics} also evaluates how well the forecasts rank them.

\begin{table}[H]
\centering\small
\caption{Observed outcome percentages by forecast horizon. Each column uses all held-out trial-quarters for that horizon as its denominator. A trial contributes one row per eligible quarter end. Unresolved means no public terminal report within the horizon; stopped early means terminated or withdrawn.}
\label{tab:outcome-distribution}
\footnotesize\setlength{\tabcolsep}{1pt}
\begin{tabular*}{\linewidth}{@{}l@{\extracolsep{\fill}}rrrr@{}}\toprule
Horizon & 6 mo & 12 mo & 24 mo & 36 mo\\\midrule
Test years & 2018--25 & 2018--24 & 2018--23 & 2018--22\\
Trial-quarters & 1,687,545 & 1,460,557 & 1,236,950 & 1,012,904\\
Trials & 175,058 & 157,077 & 140,382 & 123,626\\
\midrule
Unresolved (\%) & 89.16 & 79.00 & 62.22 & 49.49\\
Completed (\%) & 9.12 & 17.58 & 31.42 & 41.93\\
Stopped early (\%) & 1.72 & 3.42 & 6.36 & 8.58\\
\bottomrule\end{tabular*}
\end{table}

\section{Representing the Registry Versioned History}

\paragraph{Revision-Dated Trial Information.}
A trial-quarter at $t$ reads only the latest version posted on or before $t$ and its preceding versions, each dated by its recorded or estimated posting date. Relying on backfilled final records instead leaves historical evaluation highly vulnerable to look-ahead bias, as later updates silently overwrite what was actually public at $t$. Across our cohort, the final record differed from the point-in-time version in its completion date (82\% of trial-quarters), primary completion date (77\%), completion-date type (68\%), enrollment (56\%), and recruiting-site count (54\%), compared with only 5\% for phase. We therefore used the version available at each quarter end to represent what a registry user could have known on that date.

The archive marks the posting date as estimated for 38.8\% of versions, almost all posted before 2017; we used these dates unchanged. Only 1.2\%, 1.3\%, 1.6\%, and 1.9\% of held-out trial-quarters (at 6, 12, 24, and 36 months) read a version in force with an estimated date, and no terminal event date inside an outcome window was estimated. We excluded registry-linked publications (some linked articles postdate the filing), retraction records, posted results and their metadata, and the field stating why a trial stopped, which is filled in only once a trial is suspended, terminated, or withdrawn.

\begin{table*}[t]
\centering\footnotesize
\caption{One event rule for every changeable field. Each change between consecutive postings is one kind of event: added or removed (a blank field filled in or blanked, or an item or status value added or removed), up or down (a number or ordered value becomes higher or lower; for a planned number, while it stays an estimate or stays actual), realized or reverted (an estimate replaced by the actual value, or the reverse), or edited (a value changes with no order). The status is a set holding one value. For each kind ($\bullet$), the history records days since its latest occurrence ($-1$ if none), postings with it, and, for events with a magnitude, its size: the new minus the replaced value (enrollment in \%) or the number of items. Numbers also record their change since the first posting.}
\label{tab:history}
\setlength{\tabcolsep}{2pt}\footnotesize
\begin{tabular*}{\textwidth}{@{}l>{\raggedright\arraybackslash}p{0.33\textwidth}@{\extracolsep{\fill}}ccccccc>{\raggedright\arraybackslash}p{0.09\textwidth}@{}}\toprule
Field type & Examples & Added & Removed & Up & Down & Edited & Realized & Reverted & Size\\\midrule
Planned number & enrollment; start and primary completion dates & $\bullet$ & $\bullet$ & $\bullet$ & $\bullet$ & & $\bullet$ & $\bullet$ & change\\
Number & completion date, age limits, site counts & $\bullet$ & $\bullet$ & $\bullet$ & $\bullet$ & & & & change\\
Ordered code & phase, masking, date type and precision & $\bullet$ & $\bullet$ & $\bullet$ & $\bullet$ & & & & \\
Code or text & intervention model, summary, title & $\bullet$ & $\bullet$ & & & $\bullet$ & & & \\
Set of names & status, sites, countries, conditions, officials & $\bullet$ & $\bullet$ & & & & & & items\\
List of items & eligibility criteria, outcomes, arms, interventions & $\bullet$ & $\bullet$ & & & $\bullet$ & & & items\\
Registry type & arms and interventions of each type & $\bullet$ & $\bullet$ & & & & & & items\\
\bottomrule\end{tabular*}
\end{table*}

\paragraph{Current Filing and Structured History.}
Every input describes either the current filing at the forecast date (registry fields, protocol text, and LLM-extracted categories) or how the record arrived there (structured history and category history); the supplementary \texttt{feature\_dictionary.xlsx} defines each one.

The registry baseline (\textbf{Reg}; 102 inputs) holds the structured fields: status, design, phase, sponsor category, enrollment, study dates and the time to them, eligibility basics, the numbers and registry types of arms, interventions, and outcomes (6 arm and 8 intervention types, with types used by fewer than 2\% merged), and sites, personnel, and oversight. Reg also includes the days from the trial's first posting and from its latest posting to the quarter end. Listed conditions were mapped to 27 MeSH 2026 branches for diseases and for psychiatry and psychology, by exact term match or a wording dictionary, with one more input marking a trial with an unmapped condition. The dictionary was learned once from the condition wording of every trial's latest record and the archive's trial-level MeSH tags, which lack revision dates, without restriction by fold or date; it reads no outcome, and the tags are not model inputs.

Structured history (\textbf{History}; 521 inputs) is designed to pass both the most recent major updates and the frequency of changes in each field to the downstream tree model. Most of these inputs (474) follow a single event rule for every changeable field (Table~\ref{tab:history}): each change between consecutive postings is classified into one of seven event types, and for each type the history records how recently it last occurred, how large that latest change was, and how often it has happened. Another 11 inputs record the previous recruitment status and the cumulative change since the first posting for each numeric field (Table~\ref{tab:history-fields}).

Two special rules preserve the meaning of specific updates. First, for planned numeric fields (enrollment, start date, and primary completion date), we separate revisions to an estimate from transitions between estimated and actual values: replacing an estimate with an actual value is recorded as a \emph{realized} event, and the reverse as \emph{reverted}. This ensures that an actual enrollment below plan is not misread as a downward cut to the target (start dates have been marked estimated or actual only since 2017, so earlier changes appear only as up or down). Second, listed items keep their identity across postings so that rewording an entry counts as an edit rather than a removal and addition: outcomes, arms, and interventions are linked through the archive's version-to-version matching, and an added and a removed eligibility criterion in the same posting are paired when their embedding cosine similarity is at least 0.90.

The remaining 36 inputs summarize the record as a whole (Table~\ref{tab:history-derived}): progress against the trial's own plan, such as how far planned completion has moved, missed estimates, current enrollment relative to the largest planned target, and peak reported enrollment relative to the enrollment at the first posting; and updating behavior, such as posting rhythm, how overdue the next update is, and recency-weighted change counts by section. Table~\ref{tab:history-fields} lists every field.

\paragraph{Protocol Text.}
We embedded the protocol text as written at the forecast date with the frozen Qwen3-Embedding-0.6B model \citep{qwen}, masking dates, redacting sponsor names, and removing sentences announcing an outcome in the study description. Eligibility criteria, outcomes, arms, and interventions were embedded item by item and averaged within each list; the study description (brief summary, detailed description, design descriptions, and coded design fields) was embedded as one document. We generated 128-dimensional unit-normalized embeddings without an instruction prefix using the model's Matryoshka representation option; the 9,570 of 3,286,563 distinct documents (0.29\%) longer than 32,768 tokens were encoded in blocks and averaged by token count.

For each of the four sections and each horizon, a multinomial logistic regression ($L_2$ penalty, $C=0.01$) took as input the concatenated 128-dimensional mean vectors for that section (inclusion and exclusion criteria; primary, secondary, and other outcomes; arms and interventions; or the study description), together with indicators for empty lists, and returned three outcome probabilities. XGBoost \citep{xgb} then read these 48 probabilities (four sections, four horizons, three outcomes) alongside the structured inputs.

\Needspace{5\baselineskip}
\paragraph{LLM-Extracted Categories.}
As a side experiment in Section~\ref{sec:llm}, we also tested limited LLM-based feature engineering to extract more structured context from the protocol text. To guard against introducing look-ahead bias from a pretrained model's knowledge of past trials, we restricted the language model (Qwen3.6-35B-A3B \citep{qwen36}, in NVIDIA's 4-bit NVFP4 version \citep{qwen36nvfp4}) strictly to item-level categorization. Each request listed up to 40 distinct item texts of one list, drawn at random across trials and years, with the name of the list and no trial identifier, date, or other field; the model sorted every eligibility criterion into one of eight categories and every primary and secondary outcome into one of seven (Table~\ref{tab:llm-categories}). The resulting categories (30 inputs) count the current items in each category, and the category history (180 inputs) applies the history rule to them. Neither input set is part of the full model.

\section{Evaluation}
\begin{table*}[t]
\caption{Brier loss by protocol text input, structured revision history, and forecast horizon, with the relative gains. Bold marks the lowest loss per horizon. Gains are percentage reductions in loss with paired 95\% confidence intervals: Full (registry fields, protocol text, and structured history) against the registry-only baseline, and the history gain, Full against current registry fields and protocol text. Test years were 2018--2025, 2018--2024, 2018--2023, and 2018--2022, respectively.}
\label{tab:grid}\centering\footnotesize\setlength{\tabcolsep}{3pt}\renewcommand{\arraystretch}{1.12}
\begin{tabular*}{\textwidth}{@{}ll@{\extracolsep{\fill}}rrrr@{}}\toprule
Text input & Structured history & 6 months & 12 months & 24 months & 36 months\\\midrule
\multicolumn{2}{@{}l}{\textbf{Registry-only baseline (Reg)}} & 0.1600 & 0.2685 & 0.3952 & 0.4557\\\midrule
Current protocol & No & 0.1598 & 0.2682 & 0.3947 & 0.4544\\
None & Yes & 0.1580 & 0.2656 & 0.3924 & 0.4535\\
Current protocol & Yes & \textbf{0.1579} & \textbf{0.2653} & \textbf{0.3918} & \textbf{0.4521}\\
\midrule
\multicolumn{2}{@{}l}{Gain, Full vs.\ Reg, \% [95\% CI]} & 1.27 [1.17, 1.37] & 1.19 [1.08, 1.29] & 0.84 [0.72, 0.97] & 0.78 [0.63, 0.93]\\
\multicolumn{2}{@{}l}{Gain from history, Full vs.\ Reg + text} & 1.18 [1.10, 1.25] & 1.06 [0.98, 1.15] & 0.74 [0.64, 0.83] & 0.50 [0.41, 0.60]\\
\bottomrule\end{tabular*}
\end{table*}

Because a single trial contributes multiple correlated quarter ends with overlapping forecast windows, we split the data at the trial level to prevent leakage across splits: each trial was assigned to one of 100 buckets by hashing its NCT identifier, keeping all of its quarter ends together. Five folds rotate the held-out buckets: fold $k$ tests buckets $20(k-1)$ to $20k-1$, validates on the next 10 (wrapping from 99 to 0), and trains on the rest, so every trial is held out once. On January 1 of each test year, we trained on the quarter ends whose forecast window had closed in the preceding five years and scored the held-out trials' quarter ends of that year. Test years run from 2018 to the last year with complete follow-up: 2025, 2024, 2023, and 2022 at 6, 12, 24, and 36 months.

For a test year, each of the 16 text regressions (one per section and horizon $h'$) was fitted only on training-window quarter ends whose $h'$-month window had closed before January 1 of that year, whatever the horizon of the model reading it; a 6-month model for 2025, for example, reads 36-month probabilities fitted on outcomes known by January 1, 2025. Training trial-quarters were scored out of fold (the training buckets in five groups, each scored by regressions fitted on the other four), and held-out trial-quarters by regressions refitted on the whole window. No outcome unknown at the fitting date is used to fit any regression.

In our main experiment, we compared four models in a $2 \times 2$ design, with and without structured history and with and without protocol text.

To diagnose where the history gain comes from and how much history is needed, we ran three sets of follow-up experiments. First, to locate the source of the gain, we evaluated each history family (operations: status and timeline, enrollment, sites and contacts, posting activity, and sponsor and condition; protocol: design and summary, eligibility, arms and interventions, and outcomes) and each of the nine individual sections by adding each alone to registry fields and protocol text, and by removing each from the full model (Section~\ref{sec:which}). Second, we tested a compact history of 11 inputs to see how much of the full gain can be recovered with a small set of summaries (Section~\ref{sec:which}). Third, we built a separate feature ladder that adds, in order, registry fields, protocol text, \llms{}, structured history, and \llmh{} to test whether LLM-extracted protocol categories add value (Section~\ref{sec:llm}).

For each model, horizon, fold, and tree seed, we tuned XGBoost once using trials and outcomes available on January 1, 2018, the first model-fitting date for the held-out evaluation (ahead of the first quarterly forecast on March 31, 2018), and applied the selected hyperparameters to every test year: candidates were fitted on the fold's training buckets in that date's window, with text probabilities cross-fitted in the same way, and scored on its validation buckets. We searched tree depths of 8, 10, and 12, minimum child weights of 2 and 20, and $L_2$ penalties of 1 and 10, with up to 512 rounds and early stopping after 20 rounds without improvement in validation log loss, and kept the combination with the lowest validation log loss and its best round count. The learning rate (0.05), row and column subsampling (0.8), and 64 histogram bins were fixed, and no class weights were used. To reduce variance in our main estimates, we averaged predictions over three tree seeds for the main $2 \times 2$ models, the LLM feature ladder, and the compact-history model; the family models used two seeds, and the individual section models and competing-risks check used one seed. For fair comparison, Table~\ref{tab:which}, Figure~\ref{fig:sections}, and the section results compare all models against their references on the first seed.

\Needspace{5\baselineskip}
\paragraph{Scoring and uncertainty.}
Our primary metric was three-class Brier loss, defined as the mean sum of squared differences between predicted probabilities and outcome indicators \citep{scoring}, with relative reduction $100(L_{\mathrm{reference}}-L_{\mathrm{candidate}})/L_{\mathrm{reference}}$ computed from unrounded losses. For completion and early stopping, we also report the area under the ROC curve (AUROC) and average precision (AP) of the corresponding predicted probability. These metrics evaluate probabilities without fixing a decision threshold, allowing users to choose a cutoff based on their own costs; the top-5\% alert in Section~\ref{sec:secondary-metrics} illustrates one such operating rule rather than a component of the model.

We estimated 95\% confidence intervals via paired whole-trial bootstrapping with 2,000 resamples of held-out trials, keeping all quarter ends of each sampled trial together. Both models were evaluated on the same resamples, with intervals taken from the 2.5th and 97.5th percentiles of the difference; these intervals hold the fitted models fixed and are not adjusted for multiple comparisons. To compare horizons on an identical cohort, we also scored every horizon on their shared 2018--2022 test years. All primary subgroup analyses (Tables~\ref{tab:where} and~\ref{tab:phase}) are defined using only information dated on or before the forecast date; the sole exception is the reporting-lag stratification in Table~\ref{tab:lag}, which explicitly uses hindsight from each trial's first terminal report to separate past and future events.

\section{Results}
\label{sec:results}

\subsection{Does History Improve Forecasts?}
\label{sec:horizons}
\begin{table*}[t]
\caption{Where history helps (12-month outcomes, test years 2018--2024). Subgroups are defined at the quarter end $t$ from versions posted on or before $t$, follow the structure of the record, and overlap; within each block they are sorted by gain (time since the last posting by time); phases are in Table~\ref{tab:phase}. Gain: relative three-class Brier improvement of Full over Reg + text, with paired 95\% intervals. Base: the share followed by a completion or a termination or withdrawal within 12 months, the AP of a random ranking. AP: Reg + text $\to$ Full.}
\label{tab:where}\centering\scriptsize\setlength{\tabcolsep}{2pt}
\begin{tabular*}{\textwidth}{@{}l@{\extracolsep{\fill}}rlrcrc@{}}\toprule
& & & \multicolumn{2}{c}{Completion} & \multicolumn{2}{c}{Stopping}\\
\cmidrule(lr){4-5}\cmidrule(l){6-7}
Subgroup at $t$ & Share, \% & Gain, \% [95\% CI] & Base, \% & AP & Base, \% & AP\\\midrule
All trial-quarters & 100.0 & 1.06 [0.98, 1.15] & 17.6 & 0.546 $\to$ 0.558 & 3.4 & 0.091 $\to$ 0.102\\
\midrule
\multicolumn{7}{@{}l}{\emph{Time since the last posting}}\\
\quad 30 days or less & 15.6 & 1.72 [1.53, 1.90] & 15.5 & 0.664 $\to$ 0.678 & 3.0 & 0.081 $\to$ 0.095\\
\quad 31--92 days & 20.8 & 1.49 [1.35, 1.63] & 17.5 & 0.612 $\to$ 0.627 & 3.2 & 0.090 $\to$ 0.105\\
\quad 3--12 months & 45.0 & 0.99 [0.89, 1.09] & 18.8 & 0.521 $\to$ 0.533 & 3.6 & 0.095 $\to$ 0.106\\
\quad over 1 year & 18.6 & 0.44 [0.30, 0.58] & 16.4 & 0.377 $\to$ 0.384 & 3.7 & 0.091 $\to$ 0.097\\
\midrule
\multicolumn{7}{@{}l}{\emph{Status at $t$}}\\
\quad Active, not recruiting & 23.2 & 1.41 [1.23, 1.59] & 32.8 & 0.641 $\to$ 0.654 & 3.0 & 0.100 $\to$ 0.128\\
\quad Recruiting & 62.6 & 0.95 [0.86, 1.04] & 14.2 & 0.462 $\to$ 0.474 & 3.1 & 0.063 $\to$ 0.067\\
\quad Enrolling by invitation & 3.2 & 0.81 [0.41, 1.20] & 18.0 & 0.441 $\to$ 0.452 & 3.2 & 0.067 $\to$ 0.076\\
\quad Not yet recruiting & 11.0 & 0.49 [0.22, 0.77] & 4.7 & 0.329 $\to$ 0.332 & 6.2 & 0.149 $\to$ 0.163\\
\midrule
\multicolumn{7}{@{}l}{\emph{Changed in the past three months}}\\
\quad Enrollment & 3.7 & 2.56 [2.25, 2.86] & 28.6 & 0.745 $\to$ 0.761 & 2.9 & 0.093 $\to$ 0.162\\
\quad Sites and contacts & 14.8 & 1.92 [1.75, 2.09] & 16.4 & 0.683 $\to$ 0.699 & 3.1 & 0.077 $\to$ 0.097\\
\quad Status and timeline & 22.8 & 1.66 [1.53, 1.80] & 19.5 & 0.662 $\to$ 0.675 & 3.4 & 0.096 $\to$ 0.113\\
\quad Design and summary & 4.7 & 1.51 [1.22, 1.82] & 12.9 & 0.581 $\to$ 0.596 & 2.3 & 0.055 $\to$ 0.065\\
\quad Eligibility & 4.5 & 1.50 [1.20, 1.82] & 10.4 & 0.575 $\to$ 0.588 & 2.7 & 0.061 $\to$ 0.072\\
\quad Arms and interventions & 2.9 & 1.39 [1.02, 1.76] & 12.9 & 0.603 $\to$ 0.614 & 2.4 & 0.054 $\to$ 0.061\\
\quad Outcomes & 4.6 & 1.32 [1.02, 1.61] & 14.6 & 0.615 $\to$ 0.628 & 2.3 & 0.056 $\to$ 0.065\\
\quad Sponsor and condition & 0.7 & 1.24 [0.43, 2.07] & 10.4 & 0.560 $\to$ 0.564 & 2.3 & 0.064 $\to$ 0.066\\
\quad No posting & 63.9 & 0.83 [0.73, 0.92] & 18.1 & 0.489 $\to$ 0.499 & 3.6 & 0.094 $\to$ 0.103\\
\midrule
\multicolumn{7}{@{}l}{\emph{Controls}}\\
\quad No tracked field ever changed & 1.7 & 1.26 [0.59, 1.89] & 11.9 & 0.409 $\to$ 0.415 & 2.5 & 0.074 $\to$ 0.073\\
\quad Enrollment never changed & 73.8 & 0.97 [0.88, 1.06] & 14.8 & 0.488 $\to$ 0.499 & 3.7 & 0.093 $\to$ 0.100\\
\quad Primary completion date never changed & 38.1 & 0.88 [0.75, 1.00] & 11.9 & 0.484 $\to$ 0.491 & 2.9 & 0.069 $\to$ 0.074\\\bottomrule\end{tabular*}
\end{table*}

At 12 months, the held-out set covered 1,460,557 trial-quarters from 157,077 trials in 2018--2024. Adding structured history and protocol text to the registry fields reduced three-class Brier loss from 0.2685 to 0.2653, a relative gain of 1.19\% (95\% CI 1.08\% to 1.29\%; Table~\ref{tab:grid}; Figure~\ref{fig:headline}). Most of this improvement came from history: adding structured history to registry fields and protocol text reduced loss by 1.06\% (0.98\% to 1.15\%), whereas adding protocol text to registry fields alone gained 0.13\% (0.05\% to 0.20\%).

On 2018--2022, the test years shared by all horizons, the relative Brier gain from history declined with horizon: 1.10\%, 1.02\%, 0.70\%, and 0.50\% at 6, 12, 24, and 36 months, with all 95\% CIs above zero (Figure~\ref{fig:brier-history}). By contrast, the protocol-text gain rose from 0.08\% to 0.28\%, though it remained roughly half the history gain even at 36 months. Within each horizon, the history gain was positive in every individual test year (0.91\% to 1.20\% at 12 months; Figure~\ref{fig:years}). Moreover, history's AUROC gain for early stopping stayed between 0.015 and 0.017 across horizons, while its AP gain rose from 0.008 at 6 months to 0.014 at 36 months (Figure~\ref{fig:rank-years}).

\subsection{When Does History Help?}
\label{sec:where}
\begin{table*}[t]
\caption{Which history matters, and how much is needed (12-month outcomes, test years 2018--2024). Each row adds the named inputs to the model on its left: relative three-class Brier improvement and the change in the AUROC for early stopping, with paired 95\% whole-trial bootstrap intervals. Every model uses the first tree seed, the only one the section models were fitted with, as do the section results in Section~\ref{sec:which} and Figure~\ref{fig:sections}; Full's gain therefore differs slightly from its three-seed average in Table~\ref{tab:grid} (1.06\%).}
\label{tab:which}\centering\small
\begin{tabular*}{\textwidth}{@{}l@{\extracolsep{\fill}}rll@{}}\toprule
Inputs added & $n$ & Gain, \% & $\Delta$AUROC, stop\\\midrule
\multicolumn{4}{@{}l}{\emph{To Reg + text}}\\
Posting activity & 9 & 0.43 [0.37, 0.48] & 0.003 [0.001, 0.004]\\
Compact history & 11 & 0.76 [0.69, 0.83] & 0.012 [0.010, 0.014]\\
Status and timeline & 114 & 0.86 [0.78, 0.94] & 0.008 [0.006, 0.009]\\
Operational history & 233 & 1.05 [0.96, 1.14] & 0.017 [0.015, 0.019]\\
All history (Full) & 521 & 1.08 [0.99, 1.17] & 0.017 [0.015, 0.019]\\\midrule
\multicolumn{4}{@{}l}{\emph{Beyond other history}}\\
Rest of operations, to posting activity & 224 & 0.63 [0.55, 0.70] & 0.014 [0.012, 0.016]\\
Posting activity, to the rest of Full & 9 & 0.11 [0.07, 0.15] & 0.0009 [$-$0.0001, 0.0018]\\
Rest of Full, to compact history & 510 & 0.32 [0.25, 0.39] & 0.005 [0.003, 0.006]\\
Protocol, to operational history & 288 & 0.03 [$-$0.01, 0.07] & 0.000 [$-$0.001, 0.001]\\
\bottomrule\end{tabular*}
\end{table*}

The observed Brier loss was lower with history in every subgroup examined, with the largest gains appearing right after a record changed (Table~\ref{tab:where}). Any section update in the past three months produced a gain of 1.24\% to 2.56\%, compared with 1.06\% overall. Conversely, the benefit faded as records grew stale, falling from 1.72\% for records updated within 30 days to 0.44\% for those untouched for over a year. Recent enrollment revisions stood out: after an enrollment change in the past three months, history reduced Brier loss by 2.56\% (2.25\% to 2.86\%) and raised early-stopping AP from 0.093 to 0.162. When the latest posting switched enrollment from estimated to actual, where history reveals whether recruitment met or fell short of the planned target, early-stopping AUROC jumped from 0.772 to 0.837.

Crucially, the value of history was not confined to enrollment or timeline edits. Trial-quarters whose enrollment target and type had never changed still gained 0.97\% and accounted for 63\% of the total loss reduction. Where the planned primary completion date had never changed, history gained 0.88\% (0.75\% to 1.00\%), though early-stopping AP rose only from 0.069 to 0.074. Even in the 1.7\% of trial-quarters with no tracked field changes at all, knowing that the record had remained static reduced Brier loss by 1.26\% (0.59\% to 1.89\%), although it did not improve early-stopping ranking (AUROC 0.716 without and 0.710 with history). Because these edit-based subgroups overlap, all subgroup comparisons are descriptive rather than causal.

Gains also varied by trial stage and outcome. Later-stage trials benefited more, with gains of 1.68\% in Phase 3 and 1.71\% in Phase 4 versus 0.65\% in Phase 1 (Table~\ref{tab:phase}). Decomposed by realized outcome, 63\% of the total history gain came from trial-quarters that went on to complete and 30\% from those that stopped early.

\subsection{Which History Matters, and How Much Is Needed?}
\label{sec:which}
\begin{table*}[t]
\caption{Ranking metrics, Reg + text $\to$ Full, all test years of each horizon. Base: the share followed by a completion or by a termination or withdrawal (stopped) within the horizon, the AP of a random ranking. Top 5\%: at each quarter end, the 5\% of trial-quarters with the highest predicted probability of stopping are flagged; precision is the share of flags followed by a stop, and recall the share of trial-quarters followed by a stop that were flagged. The AUROC and top-5\% differences all have paired 95\% intervals above zero.}
\label{tab:binary}\centering\scriptsize\setlength{\tabcolsep}{2pt}
\begin{tabular*}{\textwidth}{@{}l@{\extracolsep{\fill}}cccccccc@{}}\toprule
& \multicolumn{2}{c}{Base, \%} & \multicolumn{2}{c}{Completed} & \multicolumn{4}{c}{Stopped}\\
\cmidrule(lr){2-3}\cmidrule(lr){4-5}\cmidrule(l){6-9}
Horizon & Compl. & Stop. & AUROC & AP & AUROC & AP & Top 5\%: prec., \% & Top 5\%: recall, \%\\\midrule
6 mo & 9.1 & 1.7 & 0.870 $\to$ 0.874 & 0.426 $\to$ 0.442 & 0.743 $\to$ 0.760 & 0.057 $\to$ 0.067 & 7.6 $\to$ 8.5 & 22.2 $\to$ 24.7\\
12 mo & 17.6 & 3.4 & 0.848 $\to$ 0.852 & 0.546 $\to$ 0.558 & 0.715 $\to$ 0.732 & 0.091 $\to$ 0.102 & 12.8 $\to$ 14.0 & 18.7 $\to$ 20.5\\
24 mo & 31.4 & 6.4 & 0.817 $\to$ 0.820 & 0.660 $\to$ 0.668 & 0.698 $\to$ 0.714 & 0.146 $\to$ 0.158 & 20.7 $\to$ 22.3 & 16.3 $\to$ 17.6\\
36 mo & 41.9 & 8.6 & 0.792 $\to$ 0.795 & 0.719 $\to$ 0.724 & 0.689 $\to$ 0.704 & 0.180 $\to$ 0.194 & 25.5 $\to$ 27.7 & 14.8 $\to$ 16.1\\
\bottomrule\end{tabular*}
\end{table*}

To see which parts of the record drive the improvement, we grouped the 521 history inputs into two families: operational history (status and timeline, enrollment, sites and contacts, posting activity, and sponsor and condition) and protocol history (design and summary, eligibility, arms and interventions, and outcomes). Operational history recovered nearly all of the observed gain (Table~\ref{tab:which}; Figure~\ref{fig:sections}). Added to registry fields and protocol text, the operations family reduced 12-month loss by 1.05\% (95\% CI 0.96\% to 1.14\%), led by status and timeline (0.86\%) and posting activity (0.43\%), and removing it from the full model cost 1.19\%. By contrast, protocol history did not help: added alone, it brought no clear gain ($-$0.10\%, $-$0.15\% to $-$0.05\%), and dropping it from the full model left accuracy virtually unchanged ($-$0.03\%, $-$0.07\% to 0.01\%). TreeSHAP attributions \citep{treeshap} are consistent with status and timeline leading the history sections (Figure~\ref{fig:importance}).

Part of the operational gain reflects how often a sponsor updates the record, but most of the early-stopping signal comes from the operational history beyond that aggregate posting activity. Posting activity alone gained 0.43\% (0.37\% to 0.48\%) over registry fields and protocol text, yet raised early-stopping AUROC by only 0.003 (0.001 to 0.004). Adding the rest of operational history on top of posting activity gained a further 0.63\% (0.55\% to 0.70\%) and lifted early-stopping AUROC by 0.014 (0.012 to 0.016), whereas adding posting activity last contributed only 0.11\% and an AUROC change indistinguishable from zero (0.0009, $-$0.0001 to 0.0018). Thus, the operational history beyond aggregate posting activity carries most of the early-stopping signal. It records when and how often each field changed as well as the direction and size of the change, so this comparison separates neither the content of a revision from its field-level timing nor clinical progress from administrative behavior.

Most of this predictive value can be captured with a small set of interpretable features. A compact history of 11 inputs (the change since the first posting in enrollment and in the start, primary completion, and completion dates; the number of postings so far and of posting days in the past 12 months, the typical gap between postings, and the overdue ratio; and the 360-day recency-weighted change counts for status and timeline, enrollment, and sites and contacts; Table~\ref{tab:which}) gained 0.76\% (0.69\% to 0.83\%) over registry fields and protocol text, recovering 70\% of the full history's gain on the same seed, and raised early-stopping AUROC by 0.012 (against 0.017 for the full model). The remaining 510 history inputs still added 0.32\% (0.25\% to 0.39\%) and 0.005 in AUROC, showing that the full history is not redundant even though most of its signal lives in simple summaries.

\label{sec:llm}Because our structured protocol history only tracks counts of protocol items (such as arms, eligibility criteria, and outcomes) being added, removed, or edited rather than what changed substantively, we also tested whether richer protocol representations would help. Using an LLM to categorize individual eligibility criteria and outcomes added little: the extracted categories gained only 0.05\% at 12 months to 0.07\% at 36 months over registry fields and protocol text (each interval above zero), but no clear gain at 6 months (0.01\%, 95\% CI $-$0.01\% to 0.04\%). Adding structured history on top of that model still gained 1.06\% at 12 months, and tracking category history gave no clear improvement at any horizon ($-$0.04\% to 0.03\%; the only interval excluding zero was a slight worsening at 6 months), even when a protocol had just changed (Tables~\ref{tab:llm} and~\ref{tab:llm-sub}). Because we deliberately restricted the LLM to item-level categorization, there remains room for richer modeling of protocol text. Protocol sections changed in 9.4\% of trial-quarters over the preceding three months (Table~\ref{tab:llm-sub}), so representations of recent protocol edits bear on a minority of forecasts; how much richer representations would add overall remains unresolved.

\subsection{Is the Gain Robust?}
\label{sec:robust}

The history gain persists, though somewhat smaller, under a single model for all horizons. To check this, we refitted registry fields with and without structured history using a single discrete-time competing-risks model, chaining 6-month interval probabilities into cumulative 6- to 36-month forecasts so that event probabilities cannot decrease at longer horizons (Appendix~\ref{app:survival}). Evaluated with one tree seed and without protocol text, history reduced loss at every horizon under both formulations (Table~\ref{tab:survival}). Averaged across the four horizons on trial-quarters with complete 36-month follow-up, history gained 0.56\% (95\% CI 0.45\% to 0.66\%) under the single competing-risks model, compared with 0.68\% (0.58\% to 0.78\%) under the four separate classifiers. Without history, both formulations achieved virtually identical accuracy (the single model's loss was 0.04\% lower, $-$0.02\% to 0.10\%).

\subsection{Does It Matter in Practice?}
\label{sec:secondary-metrics}
Because a 1\% relative Brier gain averages small probability shifts across millions of trial-quarters, Table~\ref{tab:binary} translates that improvement into practical ranking and screening performance. History improved every ranking metric at every horizon. For early stopping, it raised AUROC by 0.015 to 0.018 across horizons, lifting 12-month AUROC from 0.715 to 0.732 (95\% CI of the difference 0.016 to 0.019). By contrast, adding protocol text alone slightly lowered early-stopping AUROC at every horizon (from 0.717 to 0.715 at 12 months). Under a screening rule that flags the highest-risk 5\% of trial-quarters at each quarter end, the full model captured 20.5\% of all trial-quarters followed by an early stop within 12 months, up from 18.7\% without history (difference 1.7 points, 95\% CI 1.3 to 2.1). At that threshold, 14.0\% of flagged trial-quarters were followed by an early-stopping report within 12 months, compared with 3.4\% of all eligible trial-quarters. Across horizons, history raised top-5\% precision by 0.8 to 2.2 percentage points and recall by 1.2 to 2.4 percentage points.

At the same quarterly alert volume (73,041 alerts per model across 2018--2024, flagging the top 5\% at each quarter end), adding revision history increased the number of distinct trials flagged within 12 months before an early-stopping report by 261 (95\% CI 177 to 343): the full model flagged 4,007 of the 14,996 trials that stopped early, compared with 3,746 for registry fields and protocol text. At the same time, it flagged 1,417 fewer distinct trials whose alerts were exclusively false alarms (1,230 to 1,604). Among the 2,991 stopped trials caught by both models, there was no statistically clear difference in which model flagged a trial first: 77\% were first flagged in the same quarter, 12\% earlier by the full model, and 11\% earlier by the baseline (difference 0.9 percentage points, 95\% CI $-$0.9 to 2.7). The median lead time before the stop report was 9.1 months among the stopped trials each model caught.

\subsection{What Does the Endpoint Measure?}
\label{sec:lag}
Because our endpoint is the first public report (Section~\ref{sec:cohort}), a natural concern is that registry labels lag behind reality and that history might merely be detecting trials that have already ended. Reporting lags are indeed substantial: among the 150,285 completed cohort trials whose completion report states an actual completion date, the public report followed a median of 2.9 months later (interquartile range 1.0 to 8.4 months), and more than a year later for 17.9\%. Even when a report is late, however, our endpoint remains the first public posting of a terminal recruitment status in the registry; other registry fields or external sources may disclose relevant information sooner. To ask whether history only recognizes trials that have already ended, we split the 12-month reports by the actual end date stated in the report itself (hindsight, used only to group the evaluation, never as an input) and ranked each group against all trial-quarters not followed by such a report (Table~\ref{tab:lag}).

History improved forecasts both for trials whose recorded end date followed the forecast date $t$ and for trials whose recorded end date had already passed before being reported. For completion, it raised the AUROC by 0.0039 (95\% CI 0.0036 to 0.0043) for the 62.9\% of trial-quarters followed by a completion report whose trial ended after $t$ and by 0.0024 (0.0020 to 0.0028) for the 37.0\% whose trial had already ended by $t$. For early stopping, the order reversed: it raised the AUROC by 0.028 (0.024 to 0.031) for the 31.2\% of trial-quarters followed by a stop report whose trial had already ended by $t$ and by 0.015 (0.012 to 0.017) for the 47.7\% whose trial ended after $t$; the other 21.1\% have no actual end date. Thus, the early-stopping gain was larger when the recorded end date had already passed, and the registry does not establish when the sponsor decided to stop. The same split applies to the screening result of Section~\ref{sec:secondary-metrics}: of the 261 additional stopped trials flagged, 100 (95\% CI 40 to 157) had an alert before the actual end date stated in the stop report, 132 (83 to 178) were flagged only after it, and 29 ($-$10 to 69) had no actual end date; the gain before the end date came from terminations.

\section{Discussion}
\label{sec:discussion}

A registry snapshot misses predictive information in the record's trajectory. Structured revision history improved forecasts of public completion and early-stopping reports at every horizon, most at 6 and 12 months and after recent operational revisions, and least in records not updated for more than a year. The gain came mostly from field-level operational history (when, how often, in which direction, and by how much each operational field changed) rather than from aggregate posting activity, much of it is available from a few interpretable summaries, and it held under a single competing-risks model.

Although a 1.06\% reduction in 12-month Brier loss averaged across millions of trial-quarters appears small in percentage terms, the gain is consistent across cohorts and translates into meaningful practical screening value: at a fixed quarterly alert budget over 2018--2024, it flagged 261 more distinct trials within 12 months before an early-stopping report. Forecasting pipelines should start with operational history, which did most of the work; protocol text added less, most at 36 months. History did not improve every property of the forecasts: at 24 and 36 months the full model over-forecast the share completing by 1.7 and 3.3 percentage points, and history raised the completion calibration error by 0.25 and 0.46 points (95\% CIs above zero; Figure~\ref{fig:calibration}) while still lowering completion Brier loss, so long-horizon completion probabilities may need recalibration before use as absolute risks. We did not quantify how using final registry values in place of those available at each forecast date would change estimated performance.

Richer representations of the record's content added little here: protocol history added no clear gain beyond the operational history, and the LLM-extracted categories little. In the full model, protocol text enters only through a frozen text encoder and one linear classifier per section and horizon, and no generative language model reads, summarizes, or judges the record. In Section~\ref{sec:llm}, a generative model only classified items, in batches of unrelated texts and without the trial's identity, dates, or other fields, which leaves little room for knowledge of how the trial ended. We limited it to this role on purpose. Reading a trial's whole version history as a narrative, or judging the direction of each change, might forecast better, but a model pretrained on public text may already know how the trial ended, and in a retrospective backtest the accuracy it adds could not be told apart from what it remembers, the look-ahead that point-in-time records are meant to exclude.

\paragraph{Limitations.}
First, our endpoint is public registry disclosure rather than the clinical event itself, and part of the early-stopping gain reflects stops that had already occurred before being reported. Among trial-quarters followed by an early-stopping report within 12 months, 21.1\% lacked an actual study completion date in that report. The posting date was available for every terminal report.

Second, the cohort covers interventional trials forecast from 2008 onward with an active status and at least one update since registration, excluding trial-quarters that the registry would show as Unknown status and suspended trial-quarters; a stale or suspended trial re-enters once its record is verified again or it resumes. Results may not generalize to newly registered, dormant, or suspended trials.

Third, retrospective backtesting differs from live deployment even with careful point-in-time reconstruction: estimated posting dates (38.8\% of archived versions, almost all before 2017) make some edit recencies and training cutoffs approximate, and the 2026 MeSH vocabulary and the condition dictionary, learned from every trial's latest record, postdate our forecast years. In addition, the extent to which the pretrained text encoder and the language model saw historical trial records during pretraining is unknown.

Finally, scoring weights each trial-quarter equally, reflecting repeated quarterly forecasting; weighting each trial equally on the test set instead gave a similar 12-month gain of 1.03\% (95\% CI 0.94\% to 1.12\%).
\section{Conclusion}
Clinical trials evolve over time, and a point-in-time registry snapshot omits how a record reached its current state. Across 2.80 million point-in-time ClinicalTrials.gov trial-quarters, adding structured revision history consistently improved forecasts of public completion and early-stopping reports across 6- to 36-month horizons beyond current registry fields and protocol text. At a fixed quarterly alert budget, this incremental signal flagged more distinct trials ahead of an early-stopping report while flagging fewer distinct trials exclusively in error. Trial forecasting pipelines should therefore incorporate point-in-time operational history reconstructed from the registry versions posted by each forecast date.

\section*{Data Availability}
We used the November 12, 2026 revision of the Anamnesis Data archive, distributed for noncommercial research \citep{archive}, \texttt{c2747e29a9\allowbreak150f901ee5\allowbreak226205b474\allowbreak{}be903ebff7}, with an analytic cutoff of June 30, 2026; a column-level dictionary of all model inputs (\texttt{feature\_dictionary.xlsx}) is supplementary material.

\bibliography{references}

\begin{thebibliography}{25}
\providecommand{\natexlab}[1]{#1}
\providecommand{\url}[1]{\texttt{#1}}
\expandafter\ifx\csname urlstyle\endcsname\relax
  \providecommand{\doi}[1]{doi: #1}\else
  \providecommand{\doi}{doi: \begingroup \urlstyle{rm}\Url}\fi

\bibitem[{Anamnesis Data}(2026)]{archive}
{Anamnesis Data}.
\newblock {Clinical Trials Version History}.
\newblock Versioned dataset derived from ClinicalTrials.gov, 2026.
\newblock URL \url{https://huggingface.co/datasets/anamnesis-data/clinical_trials_history}.

\bibitem[Chen and Guestrin(2016)]{xgb}
Tianqi Chen and Carlos Guestrin.
\newblock {XGBoost: A Scalable Tree Boosting System}.
\newblock In \emph{Proceedings of the 22nd ACM SIGKDD International Conference on Knowledge Discovery and Data Mining}, pages 785--794, 2016.
\newblock \doi{10.1145/2939672.2939785}.

\bibitem[Das et~al.(2026)Das, Beigi, Aptekar, and Sun]{amend}
Trisha Das, Mandis Beigi, Jacob Aptekar, and Jimeng Sun.
\newblock {AMEND++: Benchmarking Eligibility Criteria Amendments in Clinical Trials}.
\newblock arXiv:2601.06300, 2026.
\newblock URL \url{https://arxiv.org/abs/2601.06300}.

\bibitem[Elkin and Zhu(2021)]{elkin}
Magdalyn~E. Elkin and Xingquan Zhu.
\newblock {Predictive modeling of clinical trial terminations using feature engineering and embedding learning}.
\newblock \emph{Scientific Reports}, 2021.
\newblock \doi{10.1038/s41598-021-82840-x}.

\bibitem[Ferdowsi et~al.(2023)Ferdowsi, Knafou, Borissov, Vicente~Alvarez, Mishra, Amini, and Teodoro]{ferdowsi}
Sohrab Ferdowsi, Julien Knafou, Nikolay Borissov, David Vicente~Alvarez, Rahul Mishra, Poorya Amini, and Douglas Teodoro.
\newblock {Deep learning-based risk prediction for interventional clinical trials based on protocol design: A retrospective study}.
\newblock \emph{Patterns}, 2023.
\newblock \doi{10.1016/j.patter.2023.100689}.

\bibitem[Fu et~al.(2022)Fu, Huang, Xiao, Glass, and Sun]{hint}
Tianfan Fu, Kexin Huang, Cao Xiao, Lucas~M. Glass, and Jimeng Sun.
\newblock {HINT}: Hierarchical interaction network for clinical-trial-outcome predictions.
\newblock \emph{Patterns}, 3:\penalty0 100445, 2022.
\newblock \doi{10.1016/j.patter.2022.100445}.

\bibitem[Gneiting and Raftery(2007)]{scoring}
Tilmann Gneiting and Adrian~E Raftery.
\newblock {Strictly Proper Scoring Rules, Prediction, and Estimation}.
\newblock \emph{Journal of the American Statistical Association}, 2007.
\newblock \doi{10.1198/016214506000001437}.

\bibitem[Jones et~al.(2017)Jones, Safferman, Adams, and Platts-Mills]{jones}
Christopher~W Jones, Michelle~R Safferman, Amanda~C Adams, and Timothy~F Platts-Mills.
\newblock {Discrepancies between ClinicalTrials.gov recruitment status and actual trial status: a cross-sectional analysis}.
\newblock \emph{BMJ Open}, 2017.
\newblock \doi{10.1136/bmjopen-2017-017719}.

\bibitem[Kapoor and Narayanan(2023)]{kapoor}
Sayash Kapoor and Arvind Narayanan.
\newblock Leakage and the reproducibility crisis in machine-learning-based science.
\newblock \emph{Patterns}, 4\penalty0 (9):\penalty0 100804, 2023.
\newblock \doi{10.1016/j.patter.2023.100804}.

\bibitem[Kavalci and Hartshorn(2023)]{kavalci}
Ece Kavalci and Anthony Hartshorn.
\newblock {Improving clinical trial design using interpretable machine learning based prediction of early trial termination}.
\newblock \emph{Scientific Reports}, 2023.
\newblock \doi{10.1038/s41598-023-27416-7}.

\bibitem[Kullman(2026)]{kullman}
Lars Kullman.
\newblock {Enrollment cuts and primary-outcome changes, not completion-date delays, predict the termination of industry phase 2--3 drug trials: a landmark analysis of ClinicalTrials.gov version histories}.
\newblock Research Square preprint, 2026.
\newblock URL \url{https://doi.org/10.21203/rs.3.rs-11447828/v1}.

\bibitem[Liu et~al.(2025)Liu, Wang, Cho, Roth, and Lo]{autoct}
Fengze Liu, Haoyu Wang, Joonhyuk Cho, Dan Roth, and Andrew Lo.
\newblock {AutoCT}: Automating interpretable clinical trial prediction with {LLM} agents.
\newblock In \emph{Proceedings of {EMNLP}}, pages 30945--30970, 2025.
\newblock \doi{10.18653/v1/2025.emnlp-main.1575}.

\bibitem[Lundberg et~al.(2020)Lundberg, Erion, Chen, DeGrave, Prutkin, Nair, Katz, Himmelfarb, Bansal, and Lee]{treeshap}
Scott~M. Lundberg, Gabriel Erion, Hugh Chen, Alex DeGrave, Jordan~M. Prutkin, Bala Nair, Ronit Katz, Jonathan Himmelfarb, Nisha Bansal, and Su-In Lee.
\newblock {From Local Explanations to Global Understanding with Explainable AI for Trees}.
\newblock \emph{Nature Machine Intelligence}, 2\penalty0 (1):\penalty0 56--67, 2020.
\newblock \doi{10.1038/s42256-019-0138-9}.

\bibitem[{National Library of Medicine}(n.d.{\natexlab{a}})]{ctgovhistory}
{National Library of Medicine}.
\newblock How to read a study record.
\newblock {ClinicalTrials.gov}, n.d.{\natexlab{a}}.
\newblock URL \url{https://clinicaltrials.gov/study-basics/how-to-read-study-record}.
\newblock Accessed November 20, 2026.

\bibitem[{National Library of Medicine}(n.d.{\natexlab{b}})]{ctgovstatus}
{National Library of Medicine}.
\newblock {ClinicalTrials.gov} glossary: Recruitment status, n.d.{\natexlab{b}}.
\newblock URL \url{https://clinicaltrials.gov/study-basics/glossary}.
\newblock Accessed November 20, 2026.

\bibitem[Nicolaie et~al.(2013)Nicolaie, van Houwelingen, de~Witte, and Putter]{landmark}
M.~A. Nicolaie, J.~C. van Houwelingen, T.~M. de~Witte, and H.~Putter.
\newblock {Dynamic prediction by landmarking in competing risks}.
\newblock \emph{Statistics in Medicine}, 2013.
\newblock \doi{10.1002/sim.5665}.

\bibitem[{NVIDIA}(2026)]{qwen36nvfp4}
{NVIDIA}.
\newblock {Qwen3.6-35B-A3B-NVFP4}.
\newblock Model card, Hugging Face, revision 1355db6a (accessed November 2026), 2026.
\newblock URL \url{https://huggingface.co/nvidia/Qwen3.6-35B-A3B-NVFP4}.

\bibitem[Purevdorj et~al.(2026)Purevdorj, Dennstaedt, Zwahlen, and Windisch]{purevdorj}
Ayurzana Purevdorj, Fabio Dennstaedt, Daniel~R. Zwahlen, and Paul Windisch.
\newblock An {LLM}-assisted pipeline for identifying {ClinicalTrials.gov} registry changes and their association with primary endpoint positivity.
\newblock \emph{medRxiv preprint}, 2026.
\newblock \doi{10.64898/2026.11.17.26368319}.
\newblock URL \url{https://doi.org/10.64898/2026.11.17.26368319}.

\bibitem[{Qwen Team, Alibaba}(2026)]{qwen36}
{Qwen Team, Alibaba}.
\newblock {Qwen3.6-35B-A3B}.
\newblock Model card, Hugging Face (accessed November 2026), 2026.
\newblock URL \url{https://huggingface.co/Qwen/Qwen3.6-35B-A3B}.

\bibitem[Tutz and Schmid(2016)]{tutz}
Gerhard Tutz and Matthias Schmid.
\newblock \emph{{Modeling Discrete Time-to-Event Data}}.
\newblock Springer Series in Statistics. Springer, Cham, 2016.

\bibitem[{U.S. Congress}(2007)]{fdaaa801}
{U.S. Congress}.
\newblock {Food and Drug Administration Amendments Act of 2007}, section 801.
\newblock Public Law 110--85, 2007.
\newblock URL \url{https://www.govinfo.gov/link/plaw/110/public/85}.

\bibitem[{U.S. Department of Health and Human Services}(2016)]{hhsfinalrule}
{U.S. Department of Health and Human Services}.
\newblock Clinical trials registration and results information submission.
\newblock \emph{Federal Register}, 81:\penalty0 64982--65157, 2016.
\newblock URL \url{https://www.federalregister.gov/d/2016-22129}.

\bibitem[Wang et~al.(2026)Wang, Zheng, Bao, Zhang, Zheng, Chen, Zhang, Feng, Khan, Sehgal, Rosin, Paturi, Dube, and Bergen]{ctopen}
Jianyou Wang, Youze Zheng, Longtian Bao, Hanyuan Zhang, Qirui Zheng, Yuhan Chen, Yang Zhang, Matthew Feng, Maxim Khan, Aditya~K. Sehgal, Christopher~D. Rosin, Ramamohan Paturi, Umber Dube, and Leon Bergen.
\newblock {CT Open}: An open-access, uncontaminated, live platform for the open challenge of clinical trial outcome prediction.
\newblock arXiv:2604.16742, 2026.

\bibitem[Wang et~al.(2023)Wang, Xiao, and Sun]{spot}
Zifeng Wang, Cao Xiao, and Jimeng Sun.
\newblock {SPOT}: Sequential predictive modeling of clinical trial outcome with meta-learning.
\newblock In \emph{Proceedings of {ACM-BCB}}, pages 1--11, 2023.
\newblock \doi{10.1145/3584371.3613001}.

\bibitem[Zhang et~al.(2025)Zhang, Li, Long, Zhang, Lin, Yang, Xie, Yang, Liu, Lin, Huang, and Zhou]{qwen}
Yanzhao Zhang, Mingxin Li, Dingkun Long, Xin Zhang, Huan Lin, Baosong Yang, Pengjun Xie, An~Yang, Dayiheng Liu, Junyang Lin, Fei Huang, and Jingren Zhou.
\newblock {Qwen3 Embedding: Advancing Text Embedding and Reranking Through Foundation Models}.
\newblock arXiv:2506.05176, 2025.
\newblock URL \url{https://arxiv.org/abs/2506.05176}.

\end{thebibliography}

\clearpage
\onecolumn
\appendix
\counterwithin{table}{section}\counterwithin{figure}{section}
\renewcommand{\thetable}{\thesection\arabic{table}}\renewcommand{\thefigure}{\thesection\arabic{figure}}

\section{History Inputs}
\label{app:history}

\begin{table}[h]
\centering\small
\caption{Every history field, by record section (521 history columns). Field types as in Table~\ref{tab:history}: planned number (added, removed, up, down, realized, reverted; size of the change); number (added, removed, up, down; size of the change); ordered code (added, removed, up, down); code or text (added, removed, edited); set (added, removed; items, none for status); list (added, removed, edited; items). Each kind has two or three columns: days since the latest posting with it, postings with it, and, where a size applies, its size at that posting. Numbers also record their change since the first posting. Every section also has recency-weighted change counts (half-lives of 90 and 360 days). Snapshot values computed from other fields, such as days to a milestone or the number of outcomes, change only through those fields. The full column list with definitions is in \texttt{feature\_dictionary.xlsx}.}
\label{tab:history-fields}
\setlength{\tabcolsep}{4pt}
\begin{tabular*}{\textwidth}{@{}ll@{\extracolsep{\fill}}rp{0.55\textwidth}@{}}\toprule
Family & Section & Columns & Fields and types\\\midrule
Operations & Status and timeline & 114 & recruitment status (set: each of the five non-terminal statuses added or removed); start and primary completion dates (planned number, days); completion date (number, days); their type, estimated or actual, and precision, month or day (ordered; for start and primary completion, the change to actual is the date's realization); previous status; progress against the plan: planned duration, its growth and remaining share, elapsed time against it, rate of postponement, estimated dates that passed before being revised, pre-start slips\\
 & Enrollment & 24 & enrollment (planned number, \%); enrollment type, estimated or actual (added, removed); enrollment now vs.\ the peak target, and peak enrollment vs.\ the first\\
 & Sites and contacts & 66 & sites, central contacts, overall officials, countries, regions (set); recruiting sites, sites without a status, share of sites in the United States (number); recruiting sites vs.\ their peak\\
 & Posting activity & 9 & postings in total and in the past 12 months; typical gap between postings and days since the last posting relative to it; share of postings that changed only dates\\
 & Sponsor and condition & 20 & sponsor class (code); conditions and disease areas (set)\\\midrule
Protocol & Design and summary & 82 & phase, masking, randomization, data monitoring committee (ordered); masked roles (set); intervention model, primary purpose (code); brief summary, detailed description, design descriptions, title (text)\\
 & Eligibility & 62 & inclusion and exclusion criteria (list; a reworded criterion is paired by embedding similarity); criteria text (text) and eligible sex (code); minimum and maximum age (number, years); healthy volunteers (ordered)\\
 & Arms and interventions & 104 & arms and interventions (list); arms of each of 6 and interventions of each of 8 registry types (added, removed; items)\\
 & Outcomes & 40 & primary, secondary, and other outcomes (list; an outcome moved between lists is removed from one and added to the other); longest primary time frame (number, months)\\
\bottomrule\end{tabular*}
\end{table}

\begin{table}[h]
\centering\small
\caption{Summaries of the record as a whole (36 history columns), computed from the versions posted on or before the quarter end $t$.}
\label{tab:history-derived}
\begin{tabular*}{\textwidth}{@{}l@{\extracolsep{\fill}}p{0.68\textwidth}@{}}\toprule
Input & Definition\\\midrule
\multicolumn{2}{@{}l}{\emph{Progress against the trial's own plan}}\\
Original planned duration & first planned completion minus first planned start, as at the first posting\\
Plan inflation & growth of the planned completion since the first posting, relative to the original planned time to completion\\
Plan remaining & time from $t$ to the planned completion, relative to the original planned time to completion\\
Elapsed vs.\ plan & time since the actual start, relative to the original planned duration\\
Rate of postponement & completion-date postponement posted in the past 12 months, divided by 365 days\\
Missed estimates & times an estimated start, primary completion, or completion date passed before the record changed it\\
Pre-start slips & for trials not yet started: start-date postponements, and days past the first planned start\\
Enrollment vs.\ peak target & enrollment now, planned or actual, divided by the largest enrollment ever planned\\
Peak vs.\ first enrollment & the largest enrollment so far, planned or actual, divided by the enrollment at the first posting\\
Recruiting sites vs.\ peak & recruiting sites now divided by the most ever recruiting\\\midrule
\multicolumn{2}{@{}l}{\emph{Updating behavior}}\\
Postings & number of versions posted so far, and of posting days in the past 12 months\\
Typical gap & median days between the trial's posting days\\
Days since the previous posting & days from the previous posting to the latest\\
Overdue ratio & days since the last posting divided by the typical gap\\
Date-only share & share of postings whose only tracked changes are dates, in total and in the past 12 months\\
Recent changes & per section, the sum over its changes of $0.5^{\text{age}/\text{half-life}}$, half-lives of 90 and 360 days\\
\bottomrule\end{tabular*}
\end{table}

\begin{table}[h]
\centering\footnotesize
\caption{The LLM-extracted categories (Section~\ref{sec:llm}): share of the distinct item texts of each list in each category, \%. Each distinct text was labeled once, up to 40 items of one list per request, and the model returned one category per item in a fixed output format; ``other'' was used for 2.9\% of exclusion criteria to 13.2\% of primary outcomes. When 2,000 items of each list were labeled again in a different request, 87.4\% to 90.5\% kept their category, a measure of consistency, not of accuracy. Items: 1,490,355 inclusion and 2,052,013 exclusion criteria, 636,560 primary and 1,495,975 secondary outcomes.}
\label{tab:llm-categories}
\begin{tabular}{lrr@{\quad}lrr}\toprule
Eligibility category & Inclusion & Exclusion & Outcome category & Primary & Secondary\\\midrule
Disease definition & 23.7 & 5.6 & Survival and events & 8.5 & 12.7\\
Biomarker or genetic & 3.7 & 0.8 & Response measure & 23.6 & 24.2\\
Prior or concomitant therapy & 12.8 & 22.7 & Patient-reported function & 26.6 & 28.7\\
Fitness & 17.5 & 11.1 & Safety & 14.7 & 11.1\\
Medical history & 9.9 & 44.5 & Dose finding & 3.7 & 0.2\\
Reproductive & 7.3 & 4.1 & Pharmacokinetics or -dynamics & 9.8 & 11.5\\
Demographic or administrative & 20.8 & 8.4 & Other & 13.2 & 11.6\\
Other & 4.2 & 2.9 & & &\\
\bottomrule\end{tabular}
\end{table}

\clearpage
\section{One Competing-Risks Model Instead of Four Classifiers}
\label{app:survival}
Our main analysis fits a separate classifier at each horizon, and the four forecasts for a trial-quarter need not agree: on the 1,012,904 trial-quarters scored at all four horizons, 28.3\% of the classifiers' forecasts from registry fields and structured history had a cumulative probability of completion or early stopping that fell as the horizon grew. To check that the history gain does not depend on this choice, we refitted it with one discrete-time competing-risks model \citep{tutz}. The 36 months after each quarter end were cut into six 6-month intervals. Each interval that began with the trial still unresolved was one training row, holding the trial's inputs at $t$ and the interval number, labeled with what happened in that interval: nothing, a report of completion, or a report of early stopping. Interval $k$ was used only if it ended in the five years before January 1 of the test year (the classifiers' training-window rule applied to the interval's end, $t+6k$ months; for $k=1$, 2, 4, and 6, the window of the 6-, 12-, 24-, and 36-month classifier). The model's interval probabilities were chained into cumulative probabilities at 6, 12, 24, and 36 months, which cannot fall as the horizon grows. Folds, training windows, the tuning date and grid, held-out trial-quarters and labels were those of the classifiers; the model was tuned once per fold on the interval-level validation log loss. We compared registry fields with and without structured history, without protocol text and with one tree seed, against the classifiers with the same inputs and seed.

Section~\ref{sec:robust} summarizes the results; Table~\ref{tab:survival} gives them by horizon. Without history the two formulations were about equally accurate (averaged over the four horizons, the single model's loss was 0.04\% lower, 95\% CI $-$0.02\% to 0.10\%). The single model kept most of the classifiers' history gain up to 24 months but about half at 36 months, where a classifier fitted for that horizon used the history better.

\begin{table}[h]
\centering\small
\caption{The history gain under four classifiers and under one competing-risks model. Relative three-class Brier improvement (\%) from adding structured history to registry fields, with paired 95\% whole-trial bootstrap intervals; no protocol text, one tree seed, all test years of each horizon. Difference: single model minus classifiers, in percentage points. The last row averages the loss over the four horizons on the trial-quarters scored at all of them.}
\label{tab:survival}
\begin{tabular}{lrlll}\toprule
Horizon & Trial-quarters & Four classifiers & One competing-risks model & Difference\\\midrule
6 months & 1,687,545 & 1.29 [1.20, 1.38] & 1.06 [0.99, 1.14] & $-$0.22 [$-$0.29, $-$0.16]\\
12 months & 1,460,557 & 1.05 [0.94, 1.15] & 0.95 [0.86, 1.04] & $-$0.10 [$-$0.16, $-$0.03]\\
24 months & 1,236,950 & 0.59 [0.48, 0.71] & 0.56 [0.45, 0.68] & $-$0.03 [$-$0.11, 0.04]\\
36 months & 1,012,904 & 0.39 [0.27, 0.52] & 0.18 [0.05, 0.31] & $-$0.21 [$-$0.32, $-$0.11]\\
Averaged & 1,012,904 & 0.68 [0.58, 0.78] & 0.56 [0.45, 0.66] & $-$0.12 [$-$0.19, $-$0.06]\\
\bottomrule\end{tabular}
\end{table}

\clearpage
\section{Supplementary Figures and Tables}

\begin{figure}[H]
\centering\includegraphics[width=\textwidth]{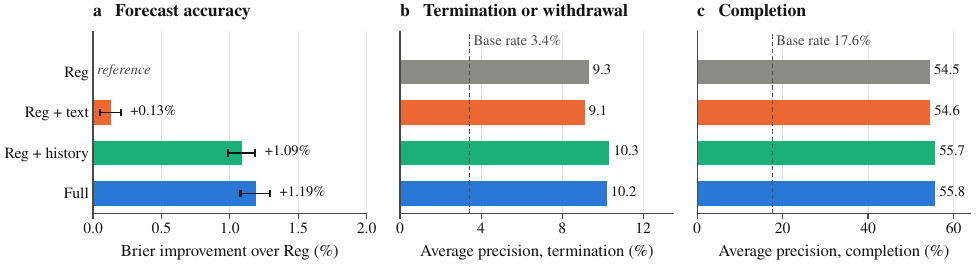}
\caption{The full model against the registry fields alone, 12-month outcomes. (a) Relative improvement in the three-class Brier score over the registry-only model, with 95\% whole-trial bootstrap intervals. (b, c) Average precision for termination or withdrawal and for completion within 12 months; dashed lines mark the base rates (3.4\% and 17.6\%), the average precision of a random ranking.}
\label{fig:headline}
\end{figure}

\begin{figure}[H]
\centering\includegraphics[width=0.5\textwidth]{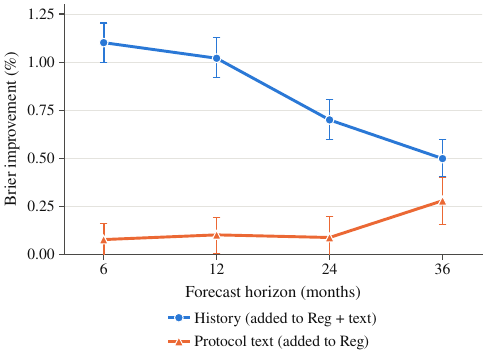}
\caption{Relative Brier improvement from the protocol text (added to registry fields) and from the record history (added to registry fields and text), on the same 1,012,904 held-out trial-quarters (test years 2018--2022) at every horizon; pointwise 95\% intervals from 2,000 paired whole-trial bootstrap samples.}
\label{fig:brier-history}
\end{figure}

\begin{figure}[H]
\centering\includegraphics[width=\textwidth]{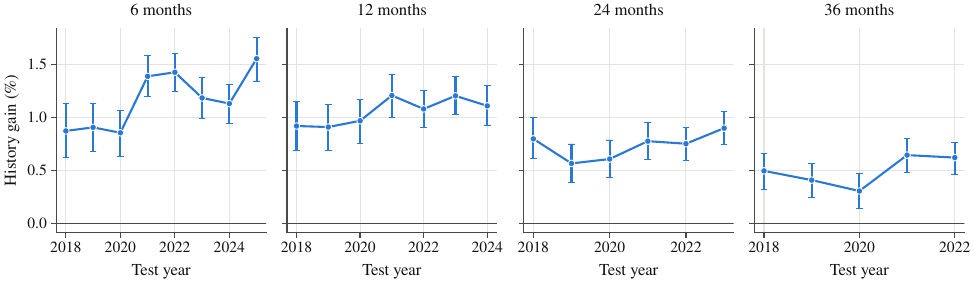}
\caption{The history gain in every test year: relative three-class Brier improvement of the full model over registry fields and protocol text, by the calendar year of the quarter end, at each horizon; 95\% whole-trial bootstrap intervals.}
\label{fig:years}
\end{figure}

\begin{figure}[H]
\centering\includegraphics[width=\textwidth]{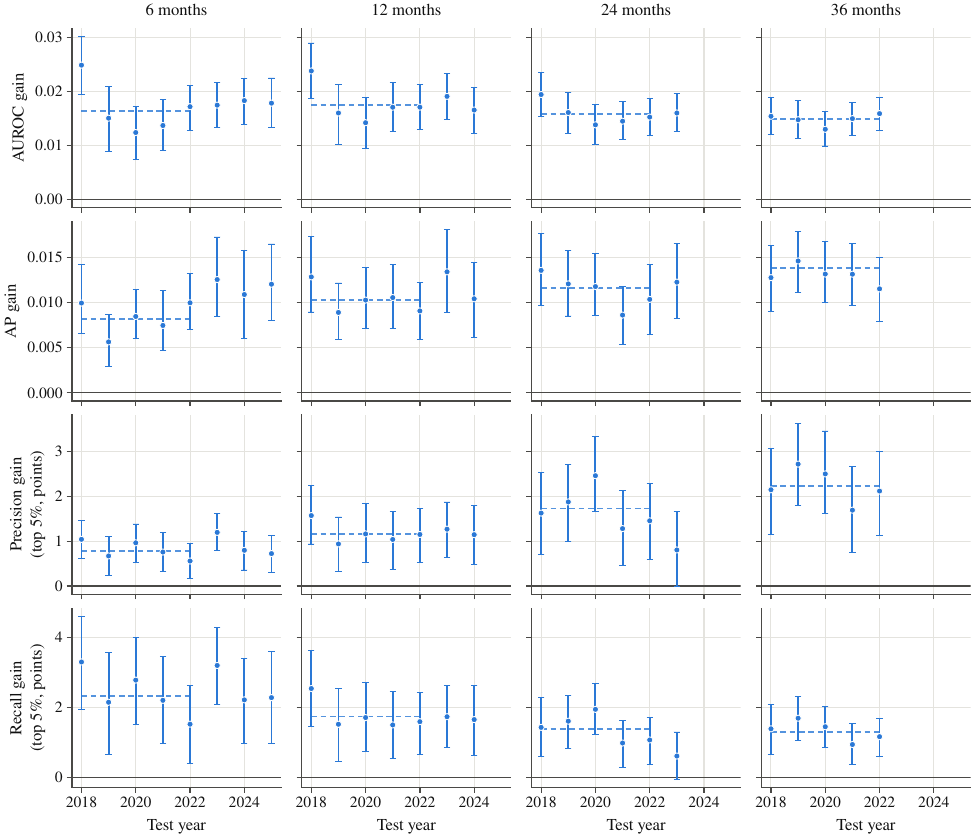}
\caption{History gain in ranking early stops in every test year (Full minus Reg + text): AUROC and AP for termination or withdrawal, and the precision and recall of the top 5\% flagged at each quarter end in percentage points (Table~\ref{tab:binary}), with 95\% whole-trial bootstrap intervals. Dashed lines show the pooled value over 2018--2022, the test years every horizon shares. All annual AUROC and AP intervals lie above zero, as do all precision and recall intervals except at 24 months in 2023.}
\label{fig:rank-years}
\end{figure}

\begin{figure}[H]
\centering\includegraphics[width=0.5\textwidth]{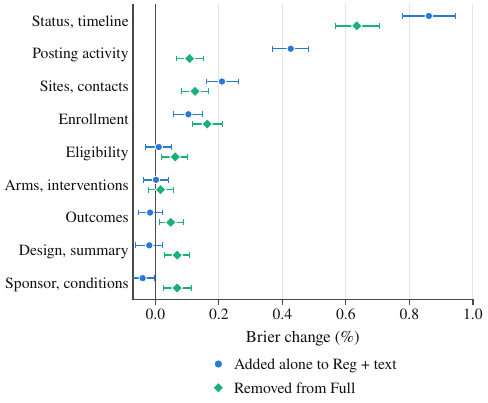}
\caption{History gain by record section (12-month outcomes): the relative Brier improvement when each section's history is added alone to registry fields and protocol text (circles), and the loss when it is removed from the full model (diamonds); 95\% intervals.}
\label{fig:sections}
\end{figure}

\begin{table}[H]
\centering\small
\caption{Where history helps, by phase (12-month outcomes, test years 2018--2024; columns as in Table~\ref{tab:where}). Not applicable: mostly device and behavioral trials.}
\label{tab:phase}
\begin{tabular}{lrrrll}\toprule
Phase at $t$ & Share, \% & Compl., \% & Stop., \% & Gain, \% [95\% CI] & AP for stopping\\\midrule
Early phase 1 & 1.8 & 14.0 & 4.5 & 0.58 [$-$0.05, 1.20] & 0.123 $\to$ 0.137\\
Phase 1 & 9.5 & 19.8 & 4.5 & 0.65 [0.37, 0.94] & 0.099 $\to$ 0.112\\
Phase 1/2 & 5.6 & 11.8 & 4.7 & 0.47 [0.09, 0.84] & 0.101 $\to$ 0.110\\
Phase 2 & 17.3 & 13.8 & 4.2 & 1.09 [0.86, 1.31] & 0.105 $\to$ 0.117\\
Phase 2/3 & 1.7 & 13.7 & 4.4 & 1.18 [0.50, 1.89] & 0.097 $\to$ 0.107\\
Phase 3 & 9.5 & 16.1 & 3.0 & 1.68 [1.35, 2.00] & 0.080 $\to$ 0.093\\
Phase 4 & 5.9 & 17.8 & 4.3 & 1.71 [1.37, 2.05] & 0.108 $\to$ 0.123\\
Not applicable & 48.7 & 19.6 & 2.7 & 1.03 [0.92, 1.15] & 0.076 $\to$ 0.085\\
\bottomrule\end{tabular}
\end{table}

\begin{figure}[H]
\centering\includegraphics[width=\textwidth]{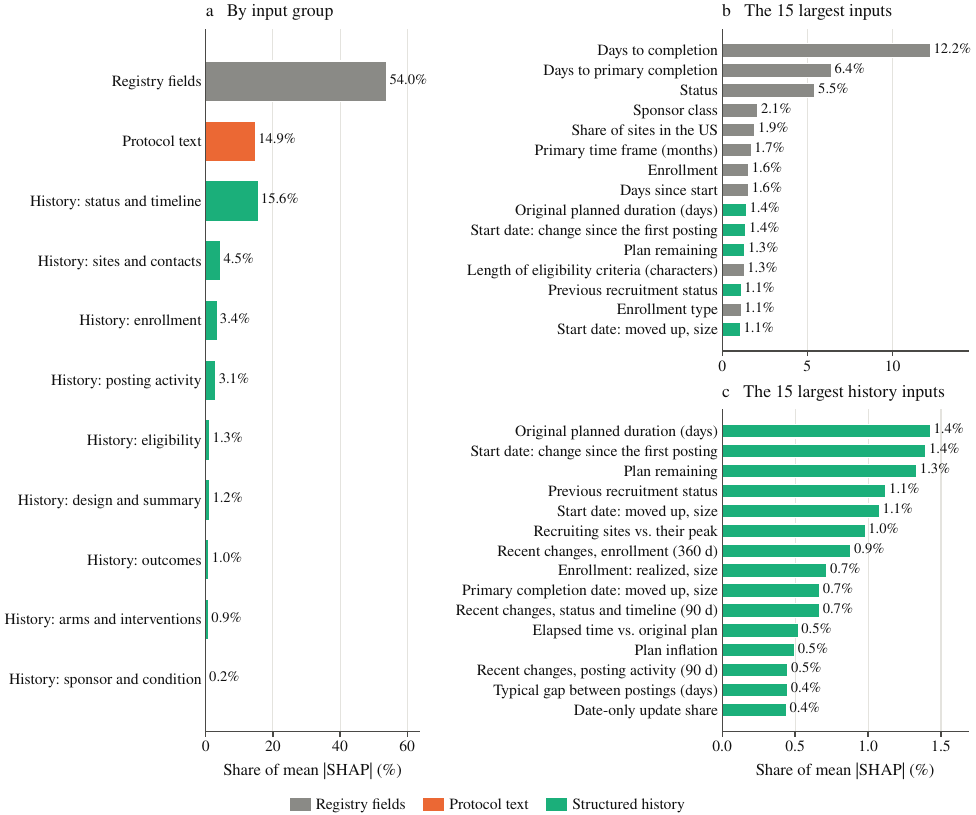}
\caption{What the full model relies on (12-month outcomes). Share of the mean absolute TreeSHAP value \citep{treeshap} over the held-out trial-quarters of fold 1 (test years 2018--2024), summed over the three outcomes: (a) by input group, with the structured history split by record section; (b) the 15 inputs with the largest shares; (c) the 15 largest structured-history inputs (``Recent changes, enrollment (360 d)'': the recency-weighted count of enrollment changes with a 360-day half-life). Each test year's model was refitted with the depth, rounds, and regularization it selected and reproduced the reported forecasts exactly. The shares describe what the model relies on, averaged over all trial-quarters, not what an input adds to the forecast (Tables~\ref{tab:grid} and~\ref{tab:llm}). Values are XGBoost's path-dependent TreeSHAP contributions to each outcome's raw score before the softmax; how credit is divided among correlated inputs depends on which of them the trees split on. Inputs that change rarely score low on this average even where they matter most: enrollment ranks only third among the history sections, although the history gain is largest after an enrollment revision (Table~\ref{tab:where}).}
\label{fig:importance}
\end{figure}

\begin{table*}[h]
\caption{What a language model adds. Three-class Brier loss as each row adds one input to the row above, the current filing's first (registry fields, protocol text, LLM-extracted categories), then the look-back's (structured history, category history); bold marks the lowest loss per horizon. Gains: relative reductions in loss with paired 95\% confidence intervals; the last row adds the categories to the full model (Table~\ref{tab:grid}). Test years as in Table~\ref{tab:grid}.}
\label{tab:llm}\centering\scriptsize\setlength{\tabcolsep}{2pt}\renewcommand{\arraystretch}{1.12}
\begin{tabular*}{\textwidth}{@{}l@{\extracolsep{\fill}}rrrr@{}}\toprule
Model & 6 months & 12 months & 24 months & 36 months\\\midrule
\multicolumn{5}{@{}l}{\emph{Current filing}}\\
Reg & 0.1600 & 0.2685 & 0.3952 & 0.4557\\
\quad + text & 0.1598 & 0.2682 & 0.3947 & 0.4544\\
\quad + \llms{} & 0.1598 & 0.2680 & 0.3945 & 0.4541\\
\multicolumn{5}{@{}l}{\emph{Current filing and look-back}}\\
\quad + history & \textbf{0.1579} & \textbf{0.2652} & \textbf{0.3914} & 0.4520\\
\quad + \llmh{} & 0.1580 & \textbf{0.2652} & \textbf{0.3914} & \textbf{0.4519}\\
\midrule
\multicolumn{5}{@{}l}{\emph{Gain, \% [95\% CI]}}\\
Categories, added to Reg + text & 0.01 [$-$0.01, 0.04] & 0.05 [0.02, 0.08] & 0.06 [0.03, 0.10] & 0.07 [0.02, 0.11]\\
History, added to Reg + text + \llms{} & 1.18 [1.10, 1.26] & 1.06 [0.97, 1.15] & 0.79 [0.70, 0.89] & 0.46 [0.37, 0.57]\\
Category history, added last & $-$0.04 [$-$0.06, $-$0.01] & $-$0.01 [$-$0.03, 0.01] & $-$0.01 [$-$0.04, 0.01] & 0.03 [$-$0.00, 0.06]\\
Categories, added to the full model & 0.02 [$-$0.01, 0.04] & 0.05 [0.02, 0.08] & 0.12 [0.09, 0.15] & 0.03 [$-$0.01, 0.07]\\
\bottomrule\end{tabular*}
\end{table*}

\begin{table}[H]
\centering\small
\caption{The language-model inputs where a protocol had just changed. Protocol changed: eligibility, outcomes, arms and interventions, or design and summary changed in the past three months (as in Table~\ref{tab:where}), from versions posted on or before $t$; no protocol change: all other trial-quarters. Relative three-class Brier gains (\%) with paired 95\% whole-trial bootstrap intervals, held-out forecasts averaged over three tree seeds, all test years of the horizon. Category history added last: Reg + text + categories + history $\to$ + category history; categories added to Full: Reg + text + history $\to$ + categories (the last two rows of Table~\ref{tab:llm}). Differences between subgroups are descriptive and were not tested.}
\label{tab:llm-sub}
\begin{tabular}{lrrll}\toprule
Trial-quarters & $n$ & Share, \% & Category history added last & Categories added to Full\\\midrule
\multicolumn{5}{@{}l}{\emph{12 months (test years 2018--2024)}}\\
Protocol changed & 137,836 & 9.4 & $-$0.01 [$-$0.07, 0.05] & 0.09 [0.01, 0.18]\\
No protocol change & 1,322,721 & 90.6 & $-$0.01 [$-$0.03, 0.01] & 0.05 [0.01, 0.08]\\
All & 1,460,557 & 100.0 & $-$0.01 [$-$0.03, 0.01] & 0.05 [0.02, 0.08]\\\midrule
\multicolumn{5}{@{}l}{\emph{36 months (test years 2018--2022)}}\\
Protocol changed & 97,598 & 9.6 & 0.04 [$-$0.03, 0.11] & 0.03 [$-$0.05, 0.12]\\
No protocol change & 915,306 & 90.4 & 0.03 [$-$0.01, 0.06] & 0.03 [$-$0.01, 0.07]\\
All & 1,012,904 & 100.0 & 0.03 [$-$0.00, 0.06] & 0.03 [$-$0.01, 0.07]\\
\bottomrule\end{tabular}
\end{table}

\begin{table}[H]
\centering\small
\caption{Reports of events still ahead at $t$ and of events already past (12-month outcomes, test years 2018--2024). Each outcome's reports are grouped by the actual end date stated in the report itself (for a terminated trial, roughly when it stopped); this hindsight only groups the evaluation. Every group is ranked against the same trial-quarters, those not followed by a report of that outcome within 12 months, so the AUROC change for all reports is the size-weighted mean of the groups'. AUROC of the outcome's probability, Reg + text $\to$ Full; differences with paired 95\% whole-trial bootstrap intervals.}
\label{tab:lag}
\begin{tabular}{lrll}\toprule
Reports, by the trial's actual end & Share of trial-quarters, \% & AUROC & $\Delta$AUROC [95\% CI]\\\midrule
\multicolumn{4}{@{}l}{\emph{Completion}}\\
Ended after $t$ & 62.9 & 0.830 $\to$ 0.834 & 0.0039 [0.0036, 0.0043]\\
Ended on or before $t$ & 37.0 & 0.880 $\to$ 0.882 & 0.0024 [0.0020, 0.0028]\\
No actual end date & 0.1 & 0.783 $\to$ 0.803 & 0.0203 [0.0064, 0.0347]\\
All completion reports & 100.0 & 0.848 $\to$ 0.852 & 0.0034 [0.0031, 0.0037]\\\midrule
\multicolumn{4}{@{}l}{\emph{Early stopping}}\\
Ended after $t$ & 47.7 & 0.678 $\to$ 0.692 & 0.0149 [0.0123, 0.0175]\\
Ended on or before $t$ & 31.2 & 0.696 $\to$ 0.724 & 0.0278 [0.0242, 0.0313]\\
No actual end date & 21.1 & 0.827 $\to$ 0.835 & 0.0084 [0.0052, 0.0115]\\
All stop reports & 100.0 & 0.715 $\to$ 0.732 & 0.0176 [0.0156, 0.0195]\\
\bottomrule\end{tabular}
\end{table}

\begin{figure}[H]
\centering\includegraphics[width=0.85\textwidth]{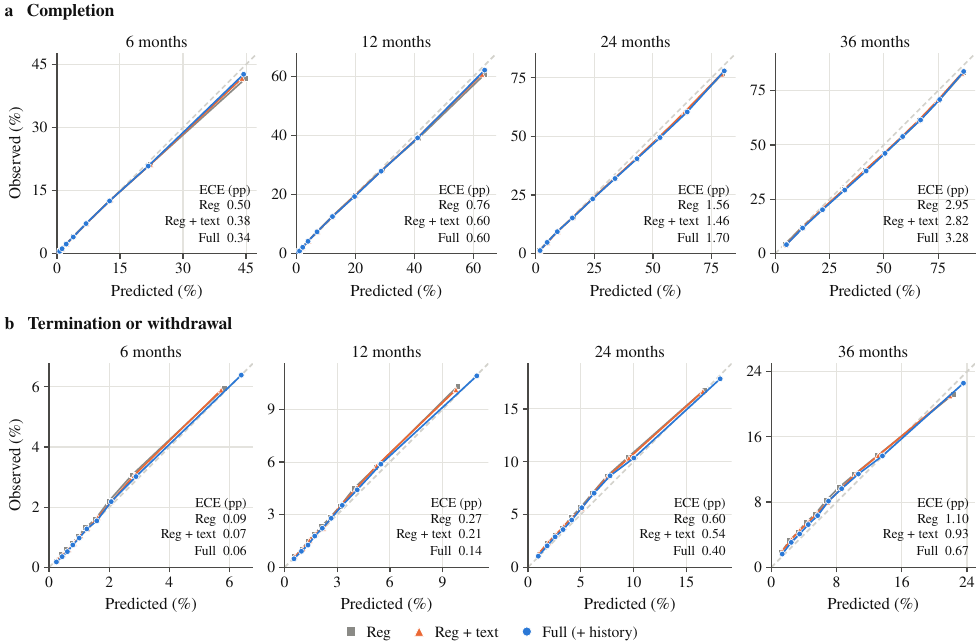}
\caption{Calibration at every horizon. Observed against predicted probability of (a) completion and (b) termination or withdrawal within $h$ months, for the registry-only model, registry fields with protocol text, and the full model. Each curve has 10 equal-count bins of the predicted probability; the dashed line is perfect calibration. ECE = expected calibration error, the row-weighted mean absolute gap between observed and predicted over the bins, in percentage points. Held-out forecasts averaged over 3 tree seeds, all test years of each horizon. Up to 12 months every ECE is at most 0.76 points (full model: completion 0.34 and 0.60; termination or withdrawal 0.06 and 0.14 at 6 and 12 months). At 24 and 36 months all three models over-predict completion, most in the middle and upper bins (full model ECE 1.70 and 3.28, against 1.46 and 2.82 for registry fields and text), and termination or withdrawal stays within about one point (full model 0.40 and 0.67).}
\label{fig:calibration}
\end{figure}

\end{document}